\documentclass[10pt,twocolumn,letterpaper]{article}
\usepackage[no-math]{fontspec}
\usepackage{amsmath,amssymb,graphicx,booktabs,multirow}
\usepackage{xcolor}
\usepackage[hyphens]{url}
\usepackage[numbers,sort&compress]{natbib}
\usepackage{caption}
\usepackage{enumitem}
\definecolor{heading}{RGB}{20,44,64}
\definecolor{accent}{RGB}{24,105,128}
\usepackage[pagebackref,breaklinks,colorlinks,allcolors=accent]{hyperref}
\hypersetup{
  pdftitle={Empowering Video Generators with High Dynamic Range via Decoupled Diffusion},
  pdfauthor={Panjun Liu, Yuanshen Guan, Jiyuan Xia, Shida Sun, Yong Li, Zhiqiang Lang, Ruikang Xu, Chang Chen, Dehua Song, Fenglong Song, Zhiwei Xiong},
  pdfkeywords={High Dynamic Range, Video Generation, Decoupled Diffusion}
}
\setlist[itemize]{noitemsep,leftmargin=*,topsep=0em}
\makeatletter
\renewcommand{\section}{\@startsection{section}{1}{\z@}
  {-10pt plus -2pt minus -2pt}{5pt}{\large\bfseries\color{heading}}}
\renewcommand{\subsection}{\@startsection{subsection}{2}{\z@}
  {-7pt plus -2pt minus -2pt}{4pt}{\fontsize{10.95}{13}\selectfont\bfseries}}
\font\subsubheading=ptmb at 10pt
\renewcommand{\subsubsection}{\@startsection{subsubsection}{3}{\z@}
  {-5pt plus -2pt minus -2pt}{3pt}{\subsubheading}}
\renewcommand{\@seccntformat}[1]{\csname the#1\endcsname.~}
\makeatother
\renewenvironment{abstract}
  {\centerline{\large\bfseries\color{heading}Abstract}\vspace*{6.6pt}\noindent\itshape\ignorespaces}
  {\par\vspace*{9pt}}

\begin{document}
\twocolumn[{%
\centering
{\fontsize{19}{21}\selectfont\bfseries\color{heading}
Empowering Video Generators with\\
High Dynamic Range via Decoupled Diffusion\par}
\vspace{11.93pt}
{\large
Panjun Liu\textsuperscript{1}\hspace{1.4em}Yuanshen Guan\textsuperscript{1}\hspace{1.4em}Jiyuan Xia\textsuperscript{1}\hspace{1.4em}Shida Sun\textsuperscript{1}\hspace{1.4em}Yong Li\textsuperscript{2}\hspace{1.4em}Zhiqiang Lang\textsuperscript{2}\\[2.14pt]
Ruikang Xu\textsuperscript{2}\hspace{1.4em}Chang Chen\textsuperscript{2}\hspace{1.4em}Dehua Song\textsuperscript{2}\hspace{1.4em}Fenglong Song\textsuperscript{2}\hspace{1.4em}Zhiwei Xiong\textsuperscript{1}\par}
\vspace{5.96pt}
\textsuperscript{1}University of Science and Technology of China\qquad
\textsuperscript{2}Huawei Technologies Ltd.\par
\vspace{14.94pt}
\begin{minipage}{\textwidth}
\centering
\captionsetup{type=figure}
\includegraphics[width=\linewidth]{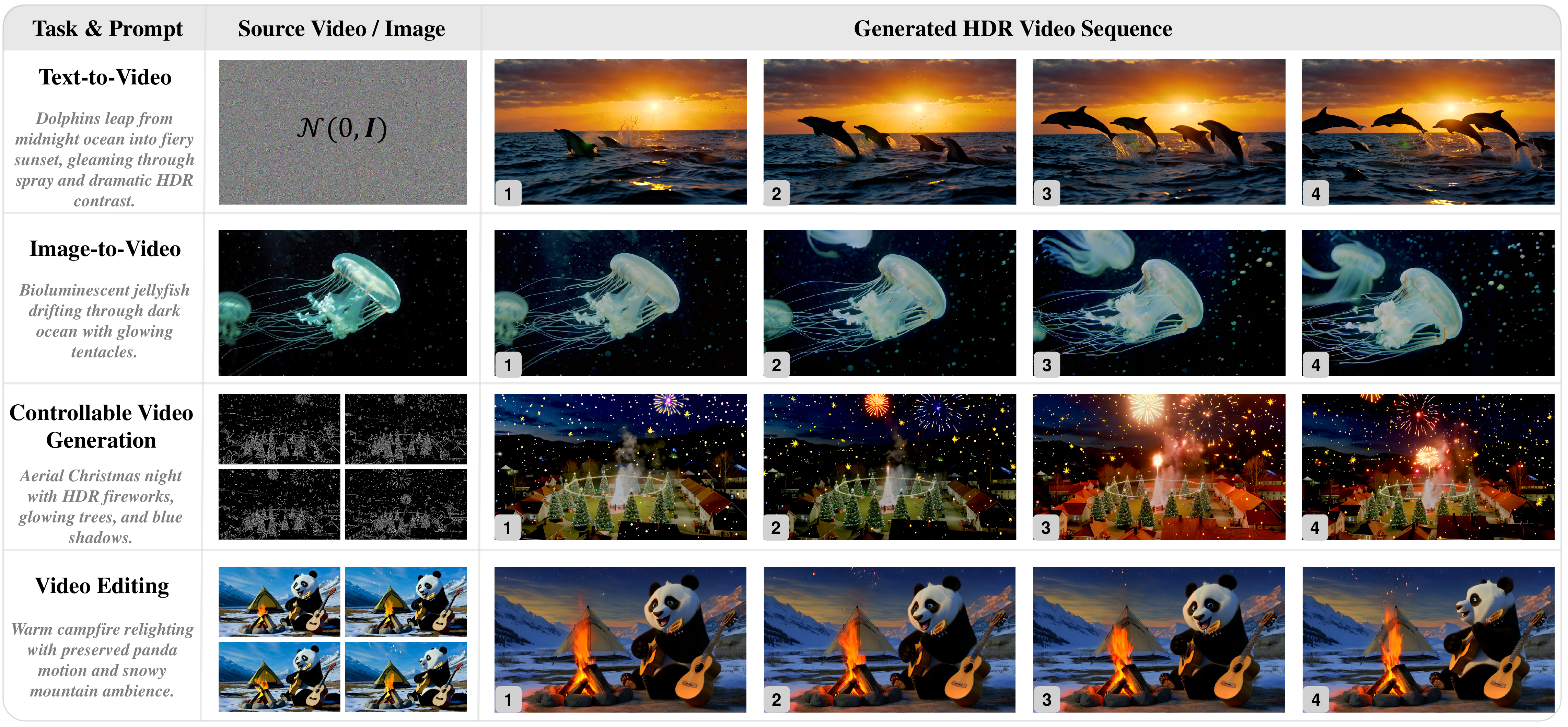}
\vspace{-5.9mm}
\caption{\textbf{Empowering SDR Video Generators with HDR Capabilities.} By decoupling dynamic range expansion from content synthesis, our framework enables pretrained SDR foundation models to generate HDR videos. Within a shared latent space, a single unified gain-map model seamlessly supports text-to-video, image-to-video, controllable generation, and video editing without task-specific fine-tuning.}
\label{fig:teaser}
\end{minipage}\par\vspace{10pt}
}]

\begin{abstract}
While standard-dynamic-range (SDR) video generation has achieved remarkable success, high-dynamic-range (HDR) video generation remains largely unexplored.
Adapting pretrained SDR generators to the HDR domain poses a fundamental dilemma: direct fine-tuning on scarce HDR data corrupts generative priors by entangling content synthesis with dynamic range expansion, while cascaded SDR-to-HDR pipelines suffer from irreversible highlight clipping and temporal flickering.
In this paper, we propose a decoupled diffusion framework that empowers pretrained SDR video generators with HDR capabilities by decomposing generation into SDR content and gain-map synthesis. This dual-branch design preserves original generative priors while enabling flexible dynamic range expansion.
To ensure cross-branch structural fidelity and computational efficiency, we devise two tailored mechanisms: Shared-Latent Coupling, which enforces spatiotemporal synchronization across branches by sharing early-stage latent trajectories; and Token Cache, which exploits the spatiotemporal sparsity of gain maps via selective token updates, achieving a $2.5\times$ real-world speedup in gain-map synthesis while preserving visual fidelity.
Finally, to facilitate research in this direction, we curate HDRVid-18K, a high-quality dataset comprising over 18K text-annotated SDR-HDR video pairs.
Extensive experiments demonstrate that our framework significantly outperforms baselines in both quality and efficiency, while transferring seamlessly across diverse video generation and editing workflows within a shared latent space without task-specific optimization.
\end{abstract}

\vspace{-4mm}
\section{Introduction}

\begin{figure}[t]
  \centering
  \includegraphics[width=\linewidth]{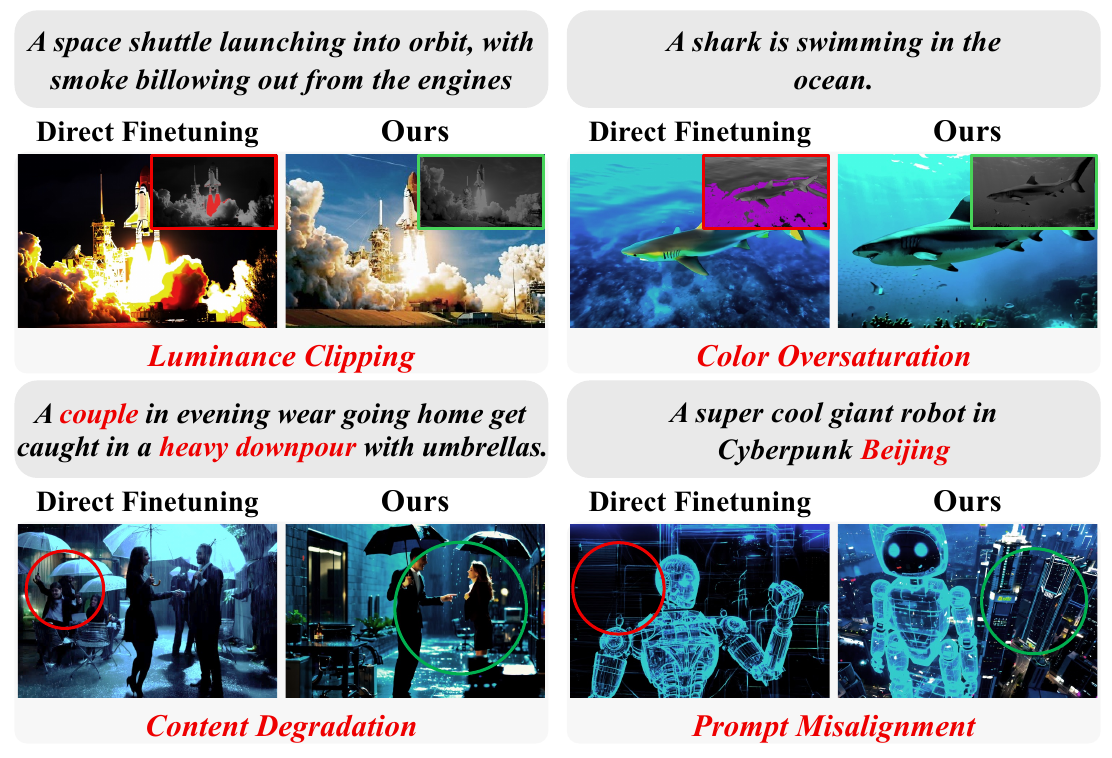}
  \vspace{-5.9mm}
\caption{\textbf{Challenges of Direct HDR Fine-Tuning.} Direct fine-tuning often leads to severe visual artifacts, including luminance clipping, color oversaturation, content degradation, and prompt misalignment (highlighted in red). Top-right insets visualize the clipped and saturated pixels.}
\vspace{-2.4mm}
  \label{fig:ours-vs-direct-finetuning}
\end{figure}
 Benefiting from an exceptionally high dynamic range and a wide color gamut, high-dynamic-range (HDR) video provides a much closer approximation to the real world~\cite{bt2100}. Despite the remarkable success of standard-dynamic-range (SDR) video generation~\cite{blattmann2023stablevideo,yang2025cogvideox,hunyuan2024,wan2025} and preliminary explorations in HDR image synthesis~\cite{wang2025lediff,guan2025gmdiffusion} and gain-map reconstruction~\cite{liao2025gmnet}, HDR video generation remains largely unexplored. To fill this gap, we propose a decoupled diffusion framework that empowers pretrained SDR video generators with HDR capabilities (Fig.~\ref{fig:teaser}).

Equipping pretrained SDR video generators with HDR capabilities typically relies on two straightforward paradigms: cascaded pipelines and direct fine-tuning. Cascaded pipelines apply an inverse tone mapping (iTM) model to generated SDR videos as an isolated post-processing step. However, beyond the domain gap of iTM models trained on real-world footage~\cite{marnerides2018expandnet,marnerides2021deephdr,chen2021sdrtv,wang2024csdrhdr}, operating solely on decoded SDR pixels suffers from irreversible highlight clipping and lacks generative spatiotemporal context, resulting in unfaithful highlight reconstruction and severe temporal flickering. Conversely, direct fine-tuning on scarce HDR data entangles content synthesis with dynamic range expansion within the latent space of pretrained SDR models~\cite{rombach2022latentdiffusion,peebles2023dit,blattmann2023stablevideo}. This corrupts learned generative priors and degrades overall visual quality (Fig.~\ref{fig:ours-vs-direct-finetuning}).

\begin{figure*}[t]
	\centering
    
	\includegraphics[width=\textwidth]{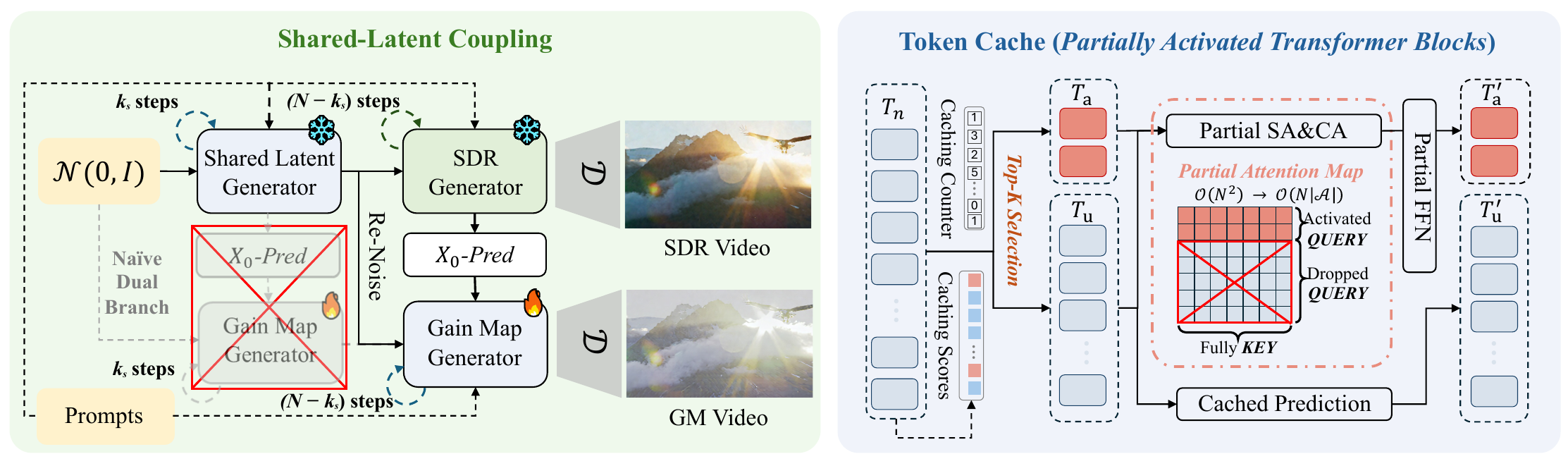}
    \vspace{-5.9mm}
	\caption{\textbf{Overview of the proposed dual-branch diffusion framework.} A frozen SDR branch structurally guides a trainable gain-map branch.
    \textbf{(Left)} Via \textbf{Shared-Latent Coupling (SLC)}, both branches share an early trajectory. At an intermediate step, the gain-map branch splits from a \textit{re-noised} SDR latent for radiometric flexibility, continuously guided by clean SDR latent predictions ($\hat{z}^S_{0,\tau}$, denoted as $X_0$-Pred).    \textbf{(Right)} \textbf{Token Cache} dynamically partitions tokens based on feature variations. Activated tokens ($T_a$, corresponding to subset $\mathcal{A}$) perform partial attention (sparse queries attending to full keys/values), while unactivated tokens ($T_u$) directly reuse cached residuals.}
    \vspace{-2.4mm}
	\label{fig:framework}
\end{figure*}

To resolve this dilemma, we propose a decoupled diffusion framework with a dual-branch architecture (Fig.~\ref{fig:framework}). Rather than directly modeling the complex HDR distribution within a single entangled space, we decompose generation into SDR content synthesis and three-channel gain-map synthesis, following the HDR-compatible gain-map representation adopted by recent standards and reconstruction pipelines~\cite{iso21496,adobe_gainmap,canham2025gainmlp}. Under this dual-branch design, a frozen SDR branch preserves original generative priors to ensure high-quality scene synthesis, while a trainable SDR-conditioned gain-map branch, initialized from the SDR generator, leverages intermediate SDR latent guidance to maintain temporal coherence and expand dynamic range.

To achieve both strict cross-branch structural fidelity and high-efficiency inference in this dual-branch design, we further address two critical technical challenges.
First, relying solely on standard conditioning injection is insufficient to lock cross-branch motion trajectories during high-noise early denoising stages. We therefore propose a Shared-Latent Coupling (SLC) mechanism to enforce spatiotemporal synchronization: in the early sampling stages, the gain-map branch directly shares the SDR latent trajectory to inherit unified structural and compositional layouts, while receiving step-wise SDR conditioning throughout the remaining denoising steps.
Moreover, to expand generative capacity beyond the inherited SDR trajectory, we incorporate a lightweight re-noising strategy at the branch-splitting point, granting the gain-map branch greater radiometric freedom to synthesize high-luminance details and wide-gamut colors.
Second, inspired by recent feature-caching accelerations in diffusion models~\cite{deepcache,liu2025teacache,zou2025toca,lv2025fastercache}, we devise a Token Cache mechanism tailored to the spatiotemporal sparsity of gain-map videos. Specifically, our mechanism dynamically identifies and updates only salient tokens within Transformer blocks via partial attention, while unactivated tokens bypass redundant computations by reusing cached predictions. This targeted sparse update achieves a $2.5\times$ real-world speedup in gain-map synthesis while preserving visual fidelity.

Finally, paired training data remain scarce for generative HDR video research. Existing HDR video benchmarks focus on reconstruction from alternating-exposure sequences~\cite{chen2021coarsetofine,shu2024realhdrv}, whereas our setting requires text-annotated SDR-HDR video pairs. To bridge this gap, we curate \textbf{HDRVid-18K}, a high-quality dataset comprising over 18K text-annotated SDR-HDR video pairs across diverse scenes and illumination conditions. Extensive experiments demonstrate that our framework significantly outperforms baselines in HDR fidelity, temporal consistency, and efficiency, while transferring seamlessly across companion generation and editing workflows sharing the latent space without task-specific optimization (Fig.~\ref{fig:teaser}).
Our main contributions are summarized as follows:
\begin{itemize}
    \item We propose a decoupled diffusion framework that empowers pretrained SDR video generators with HDR capabilities through a dual-branch architecture. By decoupling dynamic range expansion from content synthesis, it preserves generative priors and transfers seamlessly across downstream workflows within a shared latent space.
    \item We devise Shared-Latent Coupling to enforce cross-branch spatiotemporal synchronization via early trajectory sharing and re-noising, alongside Token Cache to exploit gain-map sparsity for a $2.5\times$ real-world speedup in gain-map synthesis while preserving visual fidelity.
    \item We contribute \textbf{HDRVid-18K}, the first comprehensive and text-annotated SDR-HDR paired video dataset, establishing a strong data foundation for generative HDR research.
\end{itemize}

\section{Related Work}

\subsection{SDR Video Diffusion}
Latent diffusion and diffusion transformers provide foundations for modern visual generation~\cite{rombach2022latentdiffusion,peebles2023dit}. Video diffusion models extend these foundations through temporal modules inserted into pretrained image architectures~\cite{guo2024animatediff,wu2023tuneavideo,blattmann2023stablevideo} or joint spatiotemporal modeling~\cite{bar2024lumiere}. Large-scale generators, including Sora~\cite{videogenerationmodelsasworldsimulators2024}, Wan~\cite{wan2025}, and HunyuanVideo~\cite{hunyuan2024}, further improve video quality and temporal coherence through increased data and model capacity. These SDR generators provide learned content and motion priors that can support HDR generation. We preserve these pretrained priors while adding HDR capabilities via decoupled diffusion.

\subsection{HDR Reconstruction}
HDR reconstruction spans multi-exposure fusion~\cite{debevec1997hdr,kalantari2017deep}, single-image inverse tone mapping~\cite{eilertsen2017hdr,xu2022fmnet}, and video reconstruction from alternating-exposure sequences~\cite{chen2021coarsetofine,shu2024realhdrv}. Alternating-exposure methods rely on capture conditions that generated SDR videos do not directly provide. Recent approaches also employ diffusion priors for HDR synthesis~\cite{wang2025lediff}. Gain maps offer a compact, backward-compatible representation linking SDR and HDR content~\cite{iso21496,adobe_gainmap}. While GM-Diffusion~\cite{guan2025gmdiffusion} decomposes single HDR images into SDR and gain maps, directly applying independent dual-branch diffusion to video suffers from severe cross-branch spatiotemporal drift and prohibitive computational cost. Extending such image-based formulations to video requires gain-map synthesis to remain temporally coherent and aligned with generated SDR content. Our work focuses on this cross-branch coordination when adapting pretrained SDR video generators to HDR.

\subsection{Efficient Diffusion Inference}
Diffusion acceleration includes step distillation~\cite{salimans2022progressive}, consistency models~\cite{song2023consistency}, and improved numerical solvers~\cite{lu2022dpmsolver,karras2022edm}. Architectural approaches reduce redundant computation through token merging~\cite{tome} or sparse attention~\cite{sparsevideogen,spargeattn,sparsevdit}. Feature-caching methods, including DeepCache~\cite{deepcache}, FORA~\cite{fora}, SmoothCache~\cite{smoothcache}, and TeaCache~\cite{liu2025teacache}, reuse intermediate activations across denoising steps. ToCa~\cite{zou2025toca} further performs adaptive token-wise caching with layer-dependent caching ratios. Our Token Cache targets the gain-map branch, using feature variation to guide partial token updates while balancing computational savings against HDR detail preservation.

\begingroup\setlength{\abovedisplayskip}{6pt plus 2pt minus 2pt}\setlength{\belowdisplayskip}{6pt plus 2pt minus 2pt}\setlength{\abovedisplayshortskip}{0pt plus 2pt}\setlength{\belowdisplayshortskip}{4pt plus 2pt minus 1pt}\section{Method}
\label{sec:method}

We present a unified decoupled generative framework for HDR video generation. First, we introduce our core dual-branch framework, which factorizes HDR generation into SDR content and standard-compatible gain maps~\cite{iso21496,adobe_gainmap} (Sec.~\ref{sec:dual_branch_gain_map}). Next, for aligned and efficient inference, we propose Shared-Latent Coupling (SLC) to ensure spatiotemporal consistency (Sec.~\ref{sec:shared_latent}), and a Token Cache mechanism that exploits gain-map sparsity to significantly accelerate generation (Sec.~\ref{sec:token_cache}).
Finally, we detail the training objectives for this framework (Sec.~\ref{sec:training_inference}).

\subsection{Dual-Branch Diffusion Framework} \label{sec:dual_branch_gain_map}

Given text prompt $y$, rather than learning the full HDR distribution in a single entangled latent space, we represent an HDR video sequence as the composition of an SDR content video $S$ and a radiometric gain-map video $G$~\cite{iso21496,adobe_gainmap,canham2025gainmlp}. We factorize the conditional generation process as $p(S, G \mid y)=p(S \mid y)p(G \mid S, y)$. This decomposition is our core design principle, avoiding representation entanglement by formulating dynamic range expansion as conditional residual generation over an SDR video manifold.

This factorization naturally gives rise to our asymmetric dual-branch architecture (Fig.~\ref{fig:framework}). The primary SDR branch $\mathcal{F}^{S}$, modeling $p(S \mid y)$, is deliberately frozen to act as a rigorous spatiotemporal anchor. This preserves the geometry, motion, and texture priors acquired from large-scale SDR pretraining~\cite{rombach2022latentdiffusion,blattmann2023stablevideo,chen2024videocrafter2,wan2025}. Conversely, the auxiliary gain-map branch $\mathcal{F}^{G}_{\theta}$, which models $p(G \mid S, y)$, is initialized from the pretrained backbone of $\mathcal{F}^{S}$, with its input projection expanded to accommodate the concatenated gain and SDR latents. It is optimized solely to navigate the HDR radiometric manifold by focusing on dynamic range expansion and highlight-detail generation for the already synthesized scene.

To provide a compact, physically interpretable target for this auxiliary branch, we formulate the gain map $G$ in the logarithmic domain~\cite{iso21496,canham2025gainmlp}. Given aligned linear-light HDR and SDR signals $H_{\ell}$ and $S_{\ell}$, the target log-gain is:
\begin{equation}
G = \log_2 \left( \frac{H_{\ell}+\delta_h}{S_{\ell}+\delta_s} \right), \label{eq:gain_map}
\end{equation}
where $\delta_h=\delta_s=1/64$ are fixed stability offsets that avoid zero denominators and logarithms of zero. Both signals are expressed in the same linear-light units, with $1$ corresponding to $100$ nits. We normalize $G$ to a bounded range during training. Following standard latent video generative formulations~\cite{rombach2022latentdiffusion,blattmann2023videoldm,blattmann2023stablevideo,wan2025}, all sampling occurs in latent space unless otherwise specified.
\begin{figure}[t]
\centering
\includegraphics[width=\columnwidth]{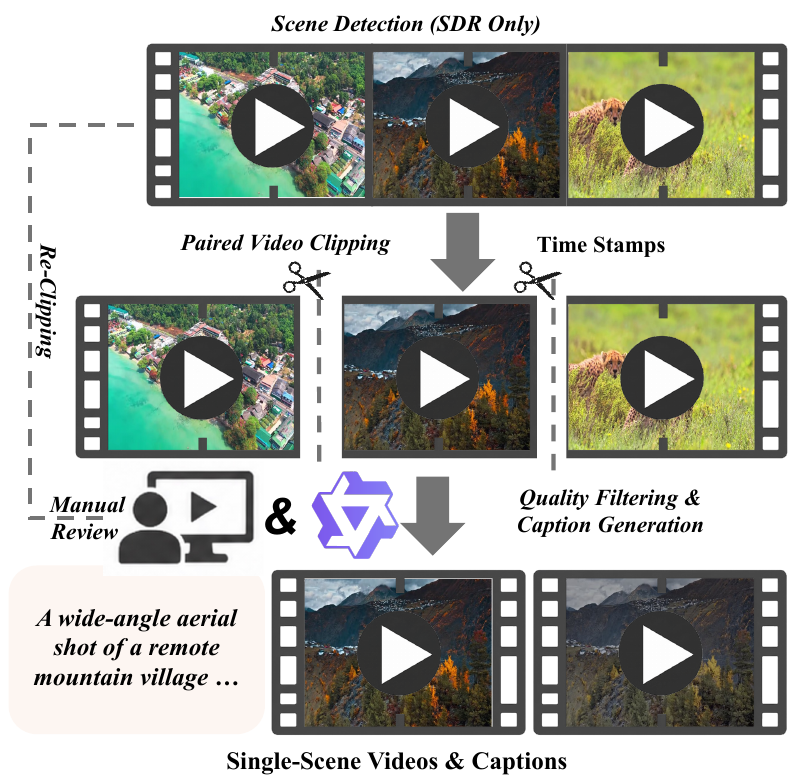}\vspace{-5pt}

\caption{\textbf{HDRVid-18K Construction Pipeline.} Paired long SDR and HDR videos undergo SDR-based scene detection to eliminate temporal discontinuities. The segmented clips form aligned SDR-HDR pairs that are manually reviewed, filtered for visual quality, and captioned for prompt-conditioned generation.}
\vspace{-3mm}
\label{fig:dataset-construction}
\end{figure}

The conditional dependence of $p(G \mid S, y)$ is explicitly enforced during the denoising process. At solver time $\tau$, the gain-map branch receives both its evolving gain-map latent $z^G_{\tau}$ and the current clean SDR latent estimate $\hat{z}^{S}_{0,\tau} = z^S_{\tau} - \tau\hat{v}^{S}_{\tau}$ derived from the velocity $\hat{v}^{S}_{\tau}$ predicted by $\mathcal{F}^{S}$:
\begin{equation}
\hat{v}^{G}_{\tau} = \mathcal{F}^{G}_{\theta} \big( [z^G_{\tau}, \hat{z}^{S}_{0,\tau}], \tau, y \big), \label{eq:gain_branch}
\end{equation}
where $[\cdot,\cdot]$ denotes channel-wise concatenation. The input projection accepts $32$ channels, comprising a $16$-channel gain latent and a $16$-channel SDR condition. This conditioning ties the gain-map vector field directly to the temporally coherent SDR trajectory at each solver step. Furthermore, because $\mathcal{F}^{G}_{\theta}$ is fine-tuned from a pretrained video generation model, it naturally inherits inter-frame stability from the video prior~\cite{blattmann2023videoldm,guo2024animatediff,wan2025}, effectively mitigating flickering during gain-map synthesis.

\begin{figure*}[t]
\centering

\includegraphics[width=\textwidth]{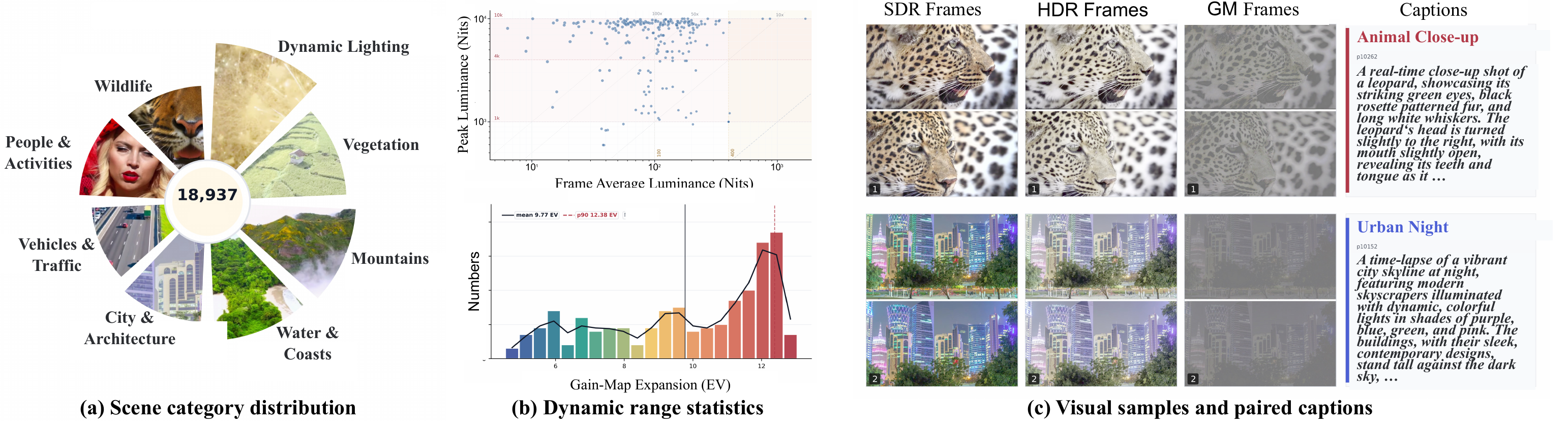}
\vspace{-5.9mm}
\caption{\textbf{HDRVid-18K Dataset Characterization.} \textbf{(a)} Scene category distribution, showing diverse semantic coverage. \textbf{(b)} Dynamic range statistics (peak vs.\ frame-average luminance and gain-map expansion distribution), demonstrating broad HDR exposure coverage with limited clipping. \textbf{(c)} Representative visual samples of SDR, HDR, and gain-map (GM) frames along with their paired text captions.}
\vspace{-3mm}
\label{fig:dataset-characterization}
\end{figure*}

At inference, the decoupled dual-branch outputs are decoded from latent space, and the predicted SDR video and log-gain recover the final HDR signal via:
\begin{equation}
\hat{H}_{\ell} = (\hat{S}_{\ell}+\delta_s)\odot 2^{\hat{G}} - \delta_h . \label{eq:hdr_reconstruction}
\end{equation}

\subsection{Shared-Latent Coupling Mechanism}
\label{sec:shared_latent}

While step-wise conditioning provides guidance, initializing the gain-map branch independently from pure noise ($\tau = 1$) often leads to spatial misalignment, as differing branch parameters cause their early trajectories to diverge even from identical initial noise. To prevent this early divergence, we propose the \textbf{Shared-Latent Coupling (SLC)} mechanism. Over an $N$-step discrete schedule $\{\tau_k\}_{k=0}^{N}$ (from $\tau_0 = 1$ to $\tau_N = 0$), we bypass independent gain-map computation during the initial steps and force both branches to share a single trajectory driven entirely by the frozen SDR generator, synchronizing foundational structural and compositional priors.

This shared trajectory continues until splitting step $k_s = \lfloor r N \rfloor$ (at flow time $\tau_{k_s}$, controlled by coupling ratio $r \in [0, 1)$), where the global scene layout is established. However, directly initializing the gain-map branch from $z^S_{\tau_{k_s}} = (1 - \tau_{k_s})\hat{z}^S_{0,\tau_{k_s}} + \tau_{k_s}\hat{\epsilon}^S_{\tau_{k_s}}$ can over-constrain extreme highlight and wide-gamut synthesis. To grant radiometric flexibility while preserving the exact flow-matching marginal distribution at $\tau_{k_s}$, we apply a variance-preserving re-noising perturbation upon splitting~\cite{sdedit}:
\begin{equation}
    z^G_{\tau_{k_s}} = (1 - \tau_{k_s})\hat{z}^S_{0,\tau_{k_s}} + \tau_{k_s}\!\left(\sqrt{1 - \alpha^2}\,\hat{\epsilon}^S_{\tau_{k_s}} + \alpha\,\epsilon_{\text{new}}\right),
    \label{eq:shared_latent_init}
\end{equation}
where $\epsilon_{\text{new}} \sim \mathcal{N}(0, I)$ is freshly sampled Gaussian noise, $\hat{\epsilon}^S_{\tau_{k_s}} = z^S_{\tau_{k_s}} + (1 - \tau_{k_s})\hat{v}^S_{\tau_{k_s}}$ is the effective noise component of $z^S_{\tau_{k_s}}$, and $\alpha \in [0, 1]$ controls perturbation strength. Setting $\alpha = 0$ exactly recovers $z^S_{\tau_{k_s}}$ for maximal structural coupling, whereas $\alpha > 0$ injects fresh stochastic degrees of freedom for dynamic range expansion without shifting the noise level away from $\tau_{k_s}$. For the remaining $N - k_s$ steps ($k > k_s$), the gain-map branch evolves along its own trajectory under continuous step-wise conditioning from $\hat{z}^S_{0,\tau_k}$ (Eq.~\eqref{eq:gain_branch}).

\subsection{Token Cache Mechanism}
\label{sec:token_cache}

Beyond bypassing early steps via Shared-Latent Coupling, across consecutive diffusion timesteps, feature variations within the gain-map branch exhibit high similarity due to its piecewise-smooth and spatially sparse nature, where rapid updates concentrate around localized highlights and motion boundaries. This redundancy suggests that exhaustive computation at every step is unnecessary.

To exploit this redundancy for faster inference, we propose \textbf{Token Cache}, a mechanism that dynamically skips redundant computations by quantifying feature evolution. Specifically, let $k \in \{k_s + 1, \dots, N\}$ index the active discrete solver step of the gain-map branch, and let $i = (f, h, w)$ index a token at frame $f$ and spatial location $(h, w)$. For the $l$-th Transformer block, we introduce the normalized hidden-state variation $d^{(k)}_{l,i}$ as our token-level similarity indicator:
\begin{equation}
    d^{(k)}_{l,i}
    =
    \frac{
        \left\| X^{(k)}_{l,i} - X^{(k-1)}_{l,i} \right\|_1
    }{
        \left\| X^{(k-1)}_{l,i} \right\|_1 + \varepsilon
    } ,
    \label{eq:token_variation}
\end{equation}
where $X^{(k)}_{l,i}$ is the hidden state of token $i$ and $\varepsilon > 0$ is a small constant for numerical stability.
By averaging $d^{(k)}_{l,i}$ over all spatiotemporal tokens $\Omega$, we obtain a block-level variation score $c^{(k)}_l = |\Omega|^{-1}\sum_{i \in \Omega} d^{(k)}_{l,i}$.

Based on this block-level indicator, Token Cache routes the computation dynamically. Crucially, when $c^{(k)}_l$ falls below a predefined threshold, the overall feature variation is deemed negligible. In this case, \textbf{the entire Transformer block is completely skipped}, and the cached residual output from the previous step is directly reused, bypassing all dense matrix multiplications to maximize acceleration.

Conversely, when $c^{(k)}_l$ exceeds the threshold, the block must be updated. Even then, to further optimize efficiency, we apply a similarity-guided partial activation strategy. Rather than computing all tokens uniformly, we activate only a salient subset of tokens $\mathcal{A}$, those with the highest individual variations $d^{(k)}_{l,i}$---while unactivated tokens reuse their specific cached residuals. To preserve the global context, the activated queries attend to the full sequence:
\begin{equation}
    Y_{\mathcal{A}}
    =
    \operatorname{Attn}
    \big(
        Q(X_{\mathcal{A}}),
        K(X_{\mathrm{all}}),
        V(X_{\mathrm{all}})
    \big).
    \label{eq:partial_attention}
\end{equation}

\subsection{Training and Inference Strategy}
\label{sec:training_inference}

During training, a pretrained VAE encodes the SDR video and target gain map into clean latents $z^S_0$ and $z^G_0$. Following flow-matching formulations~\cite{lipman2023flowmatching,liu2023rectifiedflow,esser2024rectifiedflow}, we add noise only to $z^G_0$ to obtain the noised latent $z^G_\tau$ at timestep $\tau$. The SDR latent $z^S_0$ remains noise-free. We channel-wise concatenate them to form $[z^G_\tau, z^S_0]$, which is fed into $\mathcal{F}^{G}_{\theta}$ to predict the vector-field target $v$ via a standard regression objective. Following DiffHDR~\cite{yu2026diffhdr}, we also apply synchronized brightness augmentation to paired clips during training to improve highlight reconstruction across varied exposures.

At inference, the unavailable ground-truth $z^S_0$ is replaced by the clean SDR latent estimate $\hat{z}^{S}_{0,\tau} = z^S_\tau - \tau\hat{v}^{S}_\tau$ obtained from the parallel SDR branch under the linear flow convention $z_\tau=(1-\tau)z_0+\tau\epsilon$ and $v=\epsilon-z_0$, supplying the conditioning input in Eq.~\eqref{eq:gain_branch}.

\begin{table*}[t]
\centering
\setlength{\abovecaptionskip}{5pt}
\setlength{\belowcaptionskip}{7pt}
\caption{\textbf{Quantitative Comparison of HDR Video Generation.} Bold and underlined values mark the best and second-best quality and temporal scores. Radiometric columns report dynamic range and gamut coverage statistics without a monotonic quality ranking. Abbreviations: Temp.\ Flick.\ (temporal flickering score), HL Flick.\ (highlight flickering error), DR (dynamic range), FWGP (fraction of wide-gamut pixels), EWG (extent of wide gamut), FHLP (fraction of highlight pixels), and EHL (extent of highlight luminance).}
\vspace{-2pt}
\label{tab:method_row_expanded_eval}
\providecommand{\best}[1]{\textbf{#1}}
\providecommand{\second}[1]{\underline{#1}}
\footnotesize
\setlength{\tabcolsep}{1.35pt}
\renewcommand{\arraystretch}{1.10}
\resizebox{\linewidth}{!}{%
\begin{tabular}{@{}lrrrr@{\hspace{5.5pt}}rrrr@{\hspace{5.5pt}}rr@{\hspace{5.5pt}}rrrrr@{}}
\toprule
\multirow{2}{*}{\textbf{Method}} &
\multicolumn{4}{c}{\textbf{VBench} (\%)\enspace$\uparrow$} &
\multicolumn{4}{c}{\textbf{NR-IQA}\enspace$\uparrow$} &
\multicolumn{2}{c}{\textbf{Temporal} (\%)} &
\multicolumn{5}{c}{\textbf{HDR Radiometry}} \\
\cmidrule(lr){2-5}\cmidrule(lr){6-9}\cmidrule(lr){10-11}\cmidrule(lr){12-16}
& \multicolumn{1}{c}{Aesthetic}
& \multicolumn{1}{c}{Scene}
& \multicolumn{1}{c}{Imaging}
& \multicolumn{1}{c}{Video--Text}
& \multicolumn{1}{c}{MANIQA}
& \multicolumn{1}{c}{NIMA}
& \multicolumn{1}{c}{CLIP-IQA}
& \multicolumn{1}{c}{MUSIQ}
& \multicolumn{1}{c}{Temp.\ Flick.\,$\uparrow$}
& \multicolumn{1}{c}{HL Flick.\,$\downarrow$}
& \multicolumn{1}{c}{DR (EV)}
& \multicolumn{1}{c}{FWGP}
& \multicolumn{1}{c}{EWG}
& \multicolumn{1}{c}{FHLP}
& \multicolumn{1}{c@{}}{EHL} \\
\midrule
GMNet & 65.27 & 40.70 & 70.25 & 25.47 & 0.4070 & 6.715 & 0.5992 & 72.934 & 99.330 & 3.923 & 18.62 & 0.017 & 0.000 & 0.421 & 0.008 \\
KPNet & 64.82 & 41.21 & \second{70.34} & \second{25.55} & 0.4383 & 6.744 & 0.6106 & 73.300 & 99.199 & 4.553 & 18.88 & 0.080 & 0.001 & 0.443 & 0.014 \\
FMNet & 65.24 & \second{42.37} & 70.26 & 25.51 & 0.4380 & 6.717 & 0.6155 & 73.241 & 99.249 & 3.714 & 19.35 & 0.076 & 0.001 & 0.437 & 0.010 \\
\addlinespace[1.8pt]
GM-Diffusion & 65.43 & 39.53 & 66.70 & 25.53 & 0.3701 & 5.751 & 0.5908 & 67.764 & 99.240 & \second{3.547} & 11.48 & 0.000 & 0.000 & 0.701 & 0.148 \\
LEDiff & 64.76 & 35.25 & 69.01 & 25.19 & 0.3777 & 5.966 & 0.5240 & 70.382 & \best{99.506} & 4.857 & 5.41 & 0.025 & 0.000 & 0.209 & 0.001 \\
DiffHDR & \second{65.55} & 38.88 & 70.08 & 25.51 & \second{0.4395} & \second{6.849} & \second{0.6442} & \second{73.303} & \second{99.423} & 4.428 & 10.04 & 0.002 & 0.000 & 0.093 & 0.001 \\
\addlinespace[1.8pt]
Direct FT & 62.33 & 33.94 & 63.73 & 24.63 & 0.3960 & 5.596 & 0.5808 & 68.201 & 97.829 & 28.901 & 12.94 & 0.104 & 0.019 & 0.921 & 0.530 \\
\midrule
\textbf{Ours} & \best{65.58} & \best{42.51} & \best{70.66} & \best{25.61} & \best{0.4456} & \best{6.985} & \best{0.6580} & \best{73.723} & 99.252 & \best{3.353} & 29.85 & 0.112 & 0.022 & 0.576 & 0.078 \\
\bottomrule
\end{tabular}}

\vspace{-8pt}

\end{table*}

\begin{table}[t]
\centering
\setlength{\abovecaptionskip}{5pt}
\setlength{\belowcaptionskip}{7pt}
\captionsetup{justification=raggedright,singlelinecheck=false}
\caption{\textbf{Paired HDR Reconstruction Diagnostic.} We evaluate 1,056 frames from 32 held-out SDR--HDR video pairs.}

\label{tab:paired-hdr-reconstruction}
\providecommand{\best}[1]{\textbf{#1}}
\providecommand{\second}[1]{\underline{#1}}
\footnotesize
\setlength{\tabcolsep}{1.25pt}
\renewcommand{\arraystretch}{1.10}
\resizebox{\linewidth}{!}{%
\begin{tabular}{@{}lrrrrr@{}}
\toprule
\textbf{Method}
& \multicolumn{1}{c}{PU-PSNR\,$\uparrow$}
& \multicolumn{1}{c}{PU-SSIM\,$\uparrow$}
& \multicolumn{1}{c}{VDP3-Q\,$\uparrow$}
& \multicolumn{1}{c}{CVVDP\,$\uparrow$}
& \multicolumn{1}{c@{}}{FID\,$\downarrow$} \\
\midrule
GMNet & 33.35 & 0.9503 & 8.588 & 8.083 & \second{5.456} \\
KPNet & 36.01 & \second{0.9754} & 8.536 & 8.357 & 8.703 \\
FMNet & \second{36.30} & \best{0.9757} & \second{8.722} & \second{8.518} & 8.397 \\
\addlinespace[1.8pt]
GM-Diffusion & 31.27 & 0.9274 & 8.307 & 7.847 & 6.276 \\
LEDiff & 17.49 & 0.6296 & 5.287 & 2.032 & 39.655 \\
DiffHDR & 21.37 & 0.8516 & 7.135 & 6.510 & 17.158 \\
\midrule
\textbf{Ours} & \best{38.71} & 0.9695 & \best{8.853} & \best{8.925} & \best{4.690} \\
\bottomrule

\end{tabular}}
\vspace{-3.4mm}
\end{table}

\par\endgroup\section{HDRVid-18K Construction and Analysis}
\label{sec:dataset}

To support generative gain-map training, we introduce \textbf{HDRVid-18K}, comprising 18,937 aligned SDR-HDR video clips with paired text captions. As shown in Fig.~\ref{fig:dataset-construction}, our pipeline segments videos into continuous shots via SDR-based scene detection with precise frame-level timestamp alignment. Candidate pairs then undergo two-stage filtering: Qwen3-VL~\cite{bai2025qwen3vl} performs initial visual quality assessment and video captioning, followed by manual verification to enforce scene consistency, discard suboptimal samples, validate HDR highlights, and refine text prompts.

As analyzed in Fig.~\ref{fig:dataset-characterization}, HDRVid-18K spans diverse scene categories (Fig.~\ref{fig:dataset-characterization}a) paired with fine-grained captions (Fig.~\ref{fig:dataset-characterization}c). Figure~\ref{fig:dataset-characterization}b summarizes HDR luminance and gain-map expansion statistics, with a reported mean gain-map expansion of 9.77 EV and a 90th percentile of 12.38 EV. Additional dataset specifications, including source breakdown, resolution and frame-rate statistics, color encoding, and filtering protocols, are detailed in the supplementary material.

\section{Experiments}
\label{sec:experiments}

\subsection{Experimental Setup}

\noindent\textbf{Baselines.}
We compare our framework against three paradigms: (1) \textit{Regression-based iTM} (GMNet~\cite{liao2025gmnet}, KPNet~\cite{cao2021kpnet}, and FMNet~\cite{xu2022fmnet}) and (2) \textit{Generative iTM} (GM-Diffusion~\cite{guan2025gmdiffusion}, LEDiff~\cite{wang2025lediff}, and DiffHDR~\cite{yu2026diffhdr}), both applied as two-stage post-processing cascades atop Wan2.2-generated SDR videos; and (3) \textit{Direct HDR Fine-Tuning} (\textbf{Direct FT}) of Wan2.2-T2V-A14B~\cite{wan22t2v} to validate the necessity of decoupling SDR generation from gain-map synthesis. Unlike two-stage cascades, our method generates HDR videos end-to-end directly from text prompts.

\noindent\textbf{Metrics.}
We evaluate three complementary aspects: \textit{Perceptual and Temporal Quality} on unpaired T2V outputs using VBench~\cite{huang2024vbench}, four no-reference IQA (NR-IQA) metrics (MANIQA~\cite{yang2022maniqa}, NIMA~\cite{talebi2018nima}, CLIP-IQA~\cite{wang2023clipiqa}, and MUSIQ~\cite{ke2021musiq}) evaluated after tone mapping, and Highlight Flickering (HL Flick.; mathematical formulation detailed in the supplementary material) for cross-frame HDR stability; \textit{HDR Radiometry} via per-frame dynamic range (DR), computed in EV from luminance percentiles $P_1$ and $P_{99}$ (in nits) as $\log_2(\max(P_{99},\epsilon_L)/\max(P_{1},\epsilon_L))$ with numerical stability floor $\epsilon_L=10^{-8}$ (jointly reflecting peak luminance expansion and true-black preservation down to $\epsilon_L$), alongside highlight and gamut expansion statistics (FWGP, EWG, FHLP, and EHL) as described by Guo et~al.~\cite{guo2023hdrtvdm}; and \textit{Paired Reconstruction Fidelity} via PU-PSNR and PU-SSIM~\cite{mantiuk2021pu21}, HDR-VDP-3 ($Q$ and JOD)~\cite{mantiuk2023hdrvdp3}, CVVDP~\cite{mantiuk2024cvvdp}, and tone-mapped FID~\cite{heusel2017fid}.

\noindent\textbf{Implementation Details.}
Built upon Wan2.2-T2V-A14B~\cite{wan22t2v}, our model synthesizes $81$-frame HDR videos for unpaired T2V generation at $832 \times 480$ resolution, decoupling high-noise and low-noise training stages to align with its MoE architecture. Unpaired T2V evaluations follow standard VBench prompts, while paired reconstruction is evaluated on $32$ held-out SDR-HDR test videos. Complete training and inference hyperparameters, gain-map normalization bounds, Token Cache thresholds, and baseline training protocols are provided in the supplementary material.

\begin{figure*}[t]
  \centering
  \includegraphics[width=\textwidth]{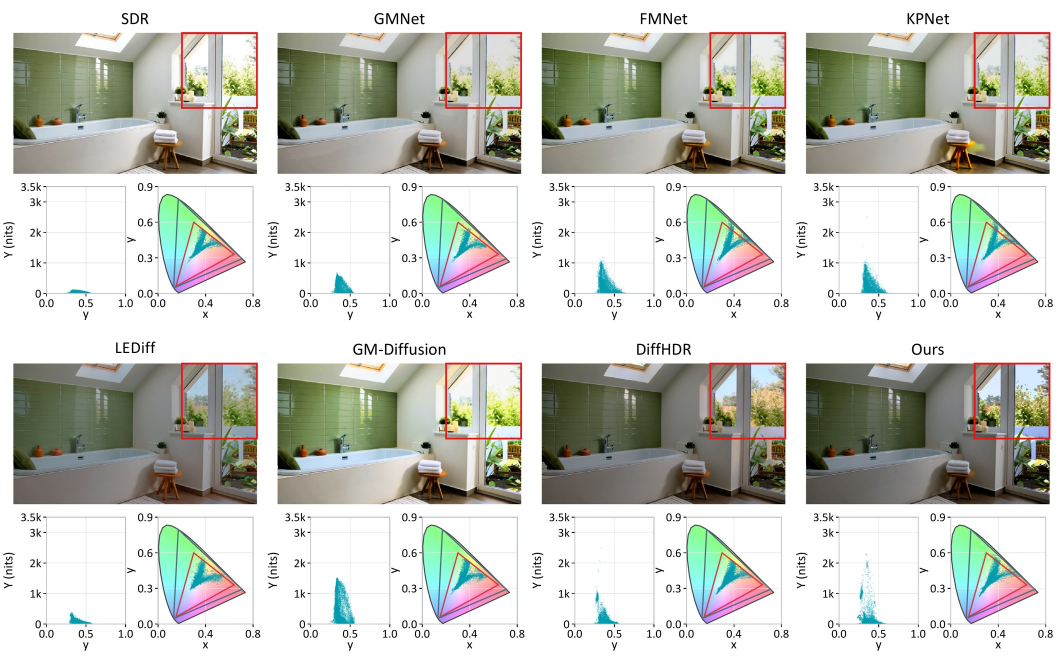}
  \vspace{-5.9mm}
  \caption{\textbf{Qualitative Comparison on a High-Contrast Indoor Bathroom Scene.} Red boxes mark the bright window and outdoor foliage. The accompanying plots visualize each method's luminance--chromaticity and color distributions. Our decoupled framework preserves structural details around the window and tiled wall while expanding the HDR luminance range.}
  \vspace{-2.5mm}
  \label{fig:main-qualitative-comparison}
\end{figure*}

\subsection{Evaluation on Text-to-Video Generation}
\subsubsection{Quantitative Analysis}

\noindent\textbf{Quantitative Comparison on Unpaired T2V Generation.}
As reported in Tab.~\ref{tab:method_row_expanded_eval}, our framework consistently outperforms competing methods across perceptual quality, semantic alignment, and temporal stability. Specifically, we achieve the highest VBench scores in aesthetics, scene, imaging quality, and video--text consistency, alongside state-of-the-art results across all four NR-IQA metrics. Crucially, whereas standard tone-mapped VBench Temporal Flickering tends to favor under-expanded, low-contrast renditions (e.g., LEDiff), our spatiotemporal design maintains strong overall coherence while reducing HDR-specific Highlight Flickering (HL Flick.) to the lowest level among all methods at $3.353\%$ (additional temporal analyses and subjective user study results on HDR displays are provided in the supplementary material).

\noindent\textbf{Perceptual--Radiometric Trade-offs.}
Table~\ref{tab:method_row_expanded_eval} also exposes inherent trade-offs among baseline paradigms when balancing visual naturalness against HDR luminance expansion. Regression-based methods under-predict peak luminance, severely suppressing highlight energy (EHL) and yielding flat renditions. Among generative baselines, multi-exposure synthesis (DiffHDR) maintains strong perceptual quality but remains overly conservative in luminance and gamut expansion. Conversely, single-image HDR diffusion models struggle with faithful radiometric scaling: LEDiff severely compresses dynamic range ($5.41$ EV) with minimal highlight energy, whereas GM-Diffusion yields superficially inflated highlight coverage and energy statistics (FHLP and EHL). However, inflating unconstrained radiometric numbers does not equate to faithful HDR: as corroborated by our qualitative visualizations (Fig.~\ref{fig:main-qualitative-comparison}), the majority of highlights synthesized by these frame-wise models are semantically meaningless, blindly over-brightening diffuse textures and non-emissive regions while inducing severe highlight flickering. In contrast, our method anchors true-black shadows down to $\epsilon_L$ while concentrating luminance expansion on physically plausible light sources and specularities and maintaining temporal stability.

\noindent\textbf{Paired SDR-to-HDR Reconstruction.}
To decouple inverse tone-mapping accuracy from upstream T2V generation variance, Tab.~\ref{tab:paired-hdr-reconstruction} evaluates paired HDR reconstruction on $32$ held-out SDR-HDR test videos ($1,056$ frames in total, averaging $33$ frames per video). Here, ground-truth SDR videos are directly encoded into clean condition latents $z^S_0$ to drive our gain-map branch $\mathcal{F}^G_\theta$ (bypassing T2V synthesis and SLC since ground-truth SDR content is fixed). On these test sequences, our method achieves the highest full-reference HDR fidelity across PU-PSNR, HDR-VDP-3 ($Q$), CVVDP, and FID, demonstrating strong generalization in recovering accurate high-luminance structures and spatiotemporal HDR quality. While FMNet obtains a slightly higher PU-SSIM, our framework substantially outperforms all baselines on HDR-native perceptual and radiometric metrics.

\begin{figure*}[t]
  \centering
  \includegraphics[width=\textwidth]{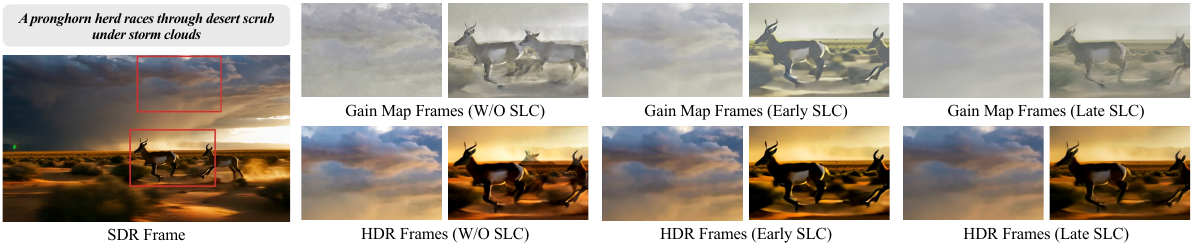}
  \vspace{-5.9mm}
  \caption{\textbf{Visual ablation of Shared-Latent Coupling (SLC).} Removing SLC ($r=0$) induces severe spatial misalignment between gain maps and HDR outputs, whereas overly late coupling suppresses fine radiometric details.}
  \vspace{-2.5mm}
  \label{fig:slc-ablation-visual}
\end{figure*}

\begin{figure}[t]
  \centering
  \includegraphics[width=0.9\linewidth]{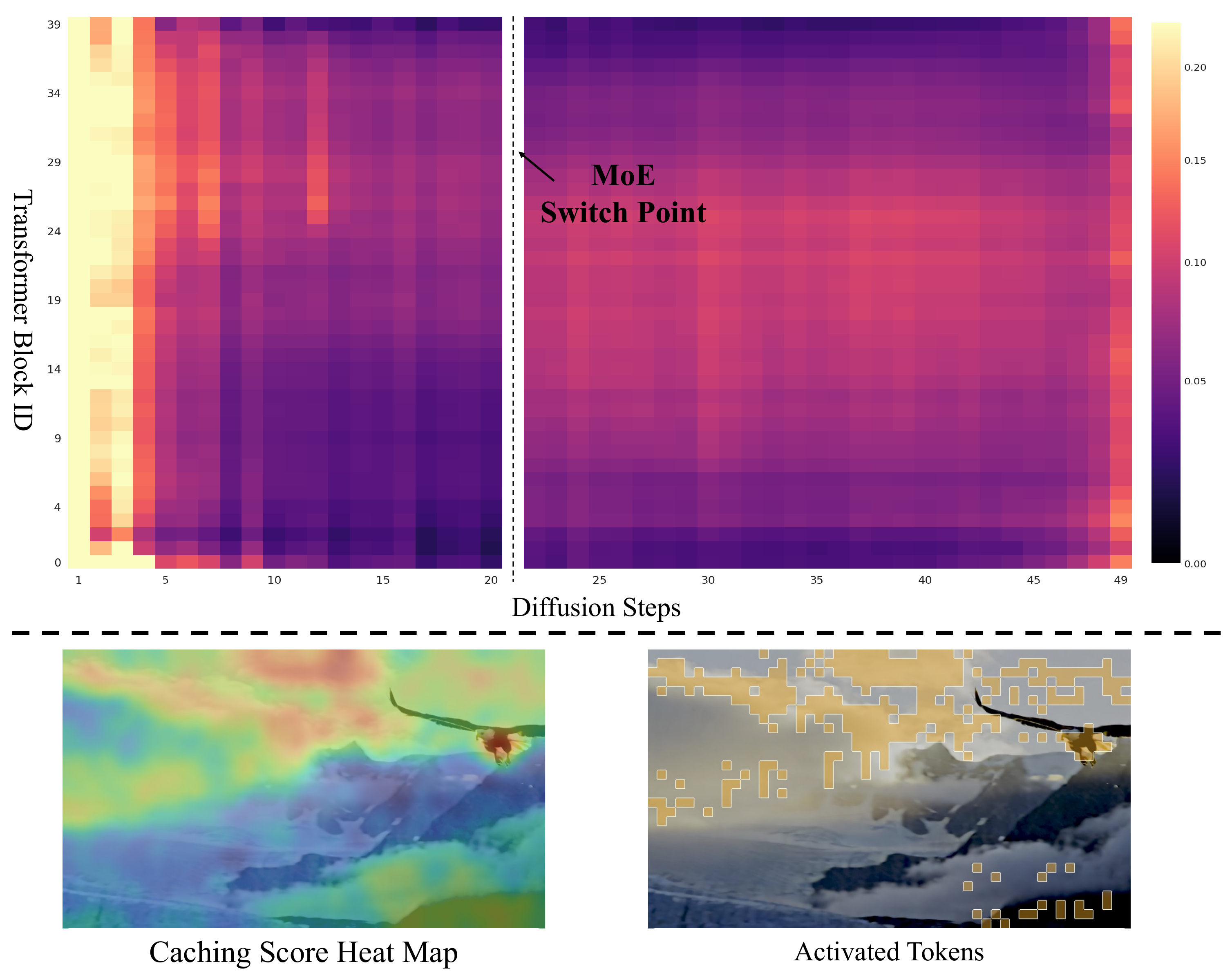}
  \vspace{-2mm}
  \caption{\textbf{Token Cache feature variation and activation analysis.} \textit{Top:} Normalized hidden-state variation across diffusion steps and Transformer blocks. \textit{Bottom:} Token-level caching score heat map (\textit{left}) and the resulting sparse activated tokens (\textit{right}), which concentrate on dynamic highlights and motion boundaries.}
  \vspace{-3.5mm}
  \label{fig:token-ablation}
\end{figure}

\subsubsection{Qualitative Comparisons}
Figure~\ref{fig:main-qualitative-comparison} compares tone-mapped frames, $Y$--$y$ luminance plots, and CIE $xy$ chromaticities on an indoor-to-outdoor scene. Regression baselines either severely under-expand outdoor highlights (GMNet, FMNet) or introduce blocky over-saturation and color shifts (KPNet). Generative baselines also struggle: DiffHDR exhibits conservative dynamic range and blurs fine foliage, LEDiff compresses highlights below $0.5\text{k}$ nits, and GM-Diffusion clusters highlights up to $1.5\text{k}$ nits—washing out local contrast while remaining trapped in BT.709. In contrast, our method preserves deep indoor shadows and smoothly expands outdoor highlights beyond $2\text{k}$ nits (peaking near $2.7\text{k}$ nits) with wide-gamut colors and crisp structural details.

\subsection{Ablation Studies}

\noindent\textbf{Shared-Latent Coupling.}
Figure~\ref{fig:slc-ablation-visual} qualitatively illustrates how the coupling ratio $r$ governs the trade-off between structural alignment and radiometric freedom. Fully decoupling the branches ($r = 0$) causes spatial drift from the SDR content, introducing noticeable haloing and boundary misalignments between the gain map and underlying scene structures. Conversely, overly late coupling forces the gain-map branch to inherit clipped SDR priors too deep into the trajectory, suppressing peak luminance and fine specular highlights. Sharing only the early trajectory anchors cross-branch spatial layout while preserving vigorous highlight expansion. Detailed hyperparameter selection and quantitative ablation experiments for SLC are provided in the supplementary material.

\noindent\textbf{Token Cache.}
As shown in Tab.~\ref{tab:gain-inference-ablation}, naive uniform step-skipping (DirectSkip) yields only a $1.4\times$ measured speedup at the cost of severe quality degradation. While TeaCache~\cite{liu2025teacache} reaches $1.7\times$ with improved fidelity, its coarse block-wise reuse overlooks the spatial sparsity of gain maps. By selectively updating dynamic highlight tokens while reusing stationary background regions, our Token Cache achieves a $2.5\times$ real-world ($3.4\times$ theoretical) branch speedup without compromising HDR fidelity. Moreover, Fig.~\ref{fig:token-ablation} shows consistently low feature variation across intermediate steps apart from initial warmup steps and a scheduled full-token cache reset at the \textit{MoE Switch Point}, where Wan2.2~\cite{wan22t2v} transitions from its high-noise to low-noise expert.

\begin{table}[t]
    \centering

    \small
    \setlength{\abovecaptionskip}{2pt}
    \setlength{\belowcaptionskip}{2pt}
    \renewcommand{\arraystretch}{1.15}

    \caption{\textbf{Effectiveness of Token Cache.} Reusing spatially stable tokens yields an optimal fidelity--efficiency Pareto front.}
    \label{tab:gain-inference-ablation}

    \resizebox{\columnwidth}{!}{%
    \begin{tabular}{@{} l cccc cc @{}}
        \toprule
        \multirow{2}{*}{\textbf{Method}} &
        \multicolumn{2}{c}{\textbf{PU-Metrics}} &
        \multicolumn{2}{c}{\textbf{HDR-VDP-3}} &
        \multicolumn{2}{c}{\textbf{Speedup}} \\
        \cmidrule(lr){2-3} \cmidrule(lr){4-5} \cmidrule(lr){6-7}
        & PU-PSNR\,$\uparrow$ & PU-SSIM\,$\uparrow$ & $Q$\,$\uparrow$ & JOD\,$\uparrow$ & Meas. & Theo. \\
        \midrule

        DirectSkip & 30.31 & 0.9866 & 9.90 & 9.87 & 1.4$\times$ & 1.7$\times$ \\
        TeaCache   & 33.42 & 0.9931 & 9.96 & \textbf{9.99} & 1.7$\times$ & 2.3$\times$ \\
        \textbf{Token Cache} & \textbf{33.83} & \textbf{0.9939} & \textbf{9.97} & \textbf{9.99} & \textbf{2.5$\times$} & \textbf{3.4$\times$} \\
        \bottomrule
    \end{tabular}}
    \vspace{-4mm}
\end{table}

\subsection{Versatile HDR Video Generation}
As shown in Fig.~\ref{fig:teaser}, because the gain-map branch conditions solely on clean SDR latent estimates and text within the shared VAE space, a single T2V-trained generator transfers zero-shot to image-to-video (I2V), controllable generation, and instruction-guided video editing without task-specific fine-tuning, faithfully preserving source motion and structure. Companion backbone specifications, inference configurations, and extensive additional qualitative comparisons and video results across these workflows are provided in the supplementary material.

\section{Conclusion}

We present a decoupled diffusion framework for HDR video generation that factorizes synthesis into SDR content and gain maps, preserving pretrained priors while enabling temporally coherent dynamic range expansion. Incorporating Shared-Latent Coupling and Token Cache, our approach achieves cross-branch synchronization and a $2.5\times$ speedup in gain-map synthesis. Powered by HDRVid-18K, it significantly outperforms baselines and transfers seamlessly across generation and editing workflows within a shared latent space without task-specific fine-tuning.

\clearpage
{\footnotesize
\setlength{\bibsep}{3pt plus 0.8pt minus 0.3pt}

}
\end{document}